\documentclass[letterpaper]{article}
\usepackage[preprint]{aaai2027}

\usepackage[hyphens]{url}
\usepackage{graphicx}
\usepackage{subcaption}
\usepackage{natbib}
\usepackage{caption}
\usepackage{amsmath}
\usepackage{amssymb}
\usepackage{booktabs}

\usepackage{algorithm}
\usepackage{algorithmic}
\usepackage{comment}
\usepackage{xcolor}

\newcommand{\alginlinecomment}[1]{%
  \unskip\hspace*{0.5em}%
  {\color{green!45!black}\itshape\texttt{//} #1}%
}
\newcommand{\algcommentline}[2][0em]{%
  \hspace*{#1}%
  {\color{green!45!black}\itshape\texttt{//} #2}\\[-1pt]%
}

\title{RelVerify: Detecting VLA Execution Failures via Task-Critical Relational State Specifications}

\author{
    Hui Li\textsuperscript{\rm 1},
    Xiaoming Wu\textsuperscript{\rm 2},
    Yao Fu\textsuperscript{\rm 1},
    Baixin Lu\textsuperscript{\rm 2},
    Hui Zhang\textsuperscript{\rm 1},
    Chaofeng Sha\textsuperscript{\rm 1},
    Xin Peng\textsuperscript{\rm 1,*},
    Zhen Dong\textsuperscript{\rm 1}
}
\affiliations{
    \textsuperscript{\rm 1}Fudan University\\
    \textsuperscript{\rm 2}TravelSky Technology Limited\\
    25113050054@m.fudan.edu.cn,
    xmwu@travelsky.com.cn,
    25213050160@m.fudan.edu.cn,
    lubaixin@bupt.edu.cn,\\
    24210240401@m.fudan.edu.cn,
    cfsha@fudan.edu.cn,
    pengxin@fudan.edu.cn,
    zhendong@fudan.edu.cn\\
    \textsuperscript{\rm *}Corresponding author.
}

\begin{document}

\maketitle

\begin{abstract}
VLA models typically output low-level actions without explicitly representing task progress or subtask completion. 
This makes it difficult for an external monitor to identify how far the task has progressed and whether the execution has deviated from the instruction.
Existing failure detectors primarily produce failure signals or verdicts based on holistic video assessments or learned policy-execution signals, without maintaining an explicit task-progress state throughout execution.
Our key observation is that, despite variations in their execution trajectories, successful executions of the same task often share a common task-level progress structure reflected in object-relation changes.
This structure can serve as an external reference for determining whether observed state transitions are consistent with the expected task progress.
Based on this observation, we propose \textit{RelVerify}. 
Given the instruction and initial object relations,  \textit{RelVerify} uses an LLM to construct a specification that describes the expected evolution of object relations throughout the task.
A deterministic verifier then checks observed object-relation changes against this specification, maintains the feasible task-progress interpretations, and detects semantic deviations.
On LIBERO-10, \textit{RelVerify} achieves a 91.0\% exact-match rate for completed-step-set tracking and 93.7\% episode-level failure recall with no observed false positives.
Real-robot experiments further support its applicability to physical manipulation tasks.
\end{abstract}

\section{Introduction}
\label{sec:introduction}
Vision-Language-Action (VLA) models are emerging as a key foundation for language-conditioned robot control, enabling a broad range of manipulation tasks with reduced reliance on task-specific policy design~\cite{ma2026survey}. 
As these models are applied to more complex and long-horizon scenarios, ensuring reliable execution has become a central concern~\cite{wang2025vlatest, hancock2025run}.

VLA models typically generate low-level actions directly from visual observations and language instructions~\cite{intelligence2025pi_, kim2024openvla}, without explicitly representing task progress, task-step boundaries, or subtask completion. This makes it difficult for an external monitor to determine how far the task has progressed and whether the current execution has deviated from the instruction. Consider the instruction ``place the mug inside the microwave and then close the microwave door.'' Observing the robot closing the microwave door alone is insufficient to determine whether the execution is correct: the action is valid only if the mug has already been placed inside the microwave, and constitutes a task-order violation otherwise. Since the policy does not explicitly indicate whether the placement subtask has been completed, the monitor cannot reliably distinguish between these two situations.

Existing failure detectors typically infer execution failures from either visual evidence or policy-derived signals. 
Video-based methods, including ARMOR~\cite{qi2026armor} and RoboFAC~\cite{ye2025robofac}, detect failures from visual cues in robot execution videos.
Policy-signal-based methods, such as SAFE~\cite{gu2026safe} and STAC~\cite{agia2024unpacking}, derive failure signals from learned policy features or the temporal consistency of predicted actions. 
Although these methods provide useful failure signals, they do not explicitly track how the semantic state of the task evolves during execution, offering limited insight into when and how the execution departs from the instruction.

To address this limitation, we investigate whether an external monitor can derive an explicit, instruction-grounded task specification that enables tracking the semantic state of the task and detecting deviations from the instruction.

Our key observation is that successful executions of the same manipulation task, despite substantial variation in their low-level trajectories, often exhibit a common progression of object-relation changes. For example, executions of ``place the mug inside the microwave'' may involve different approach paths, grasp poses, and placement motions, yet share the same relational progression: a grasp relation is first established between the gripper and the mug, followed by a containment relation between the mug and the microwave. This shared relation-change structure allows task execution to be represented as a partially ordered evolution of object relations.

Building on this observation, we propose \textit{RelVerify}, an external monitor for detecting semantic deviations in language-conditioned manipulation tasks. 
\textit{RelVerify} represents the expected task progress with a specification consisting of partially ordered task steps, each defined by the relations required before the step and those expected after its completion.
To construct this specification, \textit{RelVerify} draws on the commonsense knowledge of a pretrained LLM to infer the task steps and their dependencies from the instruction and initial object relations.
\textit{RelVerify} then checks observed object-relation changes against the specification and maintains a set of feasible task-progress interpretations, each interpretation representing a possible assignment of completed and active task steps consistent with the specification and observations. 
A semantic deviation is detected when no feasible task-progress interpretation remains. At termination, the execution is considered valid if at least one remaining interpretation satisfies the completion requirements of the instruction.

We evaluate \textit{RelVerify} on LIBERO-10~\cite{liu2023libero} and real-robot manipulation tasks. 
On LIBERO-10, \textit{RelVerify} achieves 93.7\% episode-level failure recall with no observed false positives, outperforming the compared detectors, while attaining a 91.0\% exact-match rate for completed-step-set tracking. 
These results demonstrate effective failure detection and task-progress tracking in simulation. 
In real-robot experiments, \textit{RelVerify} correctly accepts all 20 successful executions and detects all 80 evaluated error executions, while achieving a 96.0\% exact-match rate for completed-step-set tracking. These results further support its applicability to physical manipulation tasks.
Our code and evaluation data are available at \mbox{\pdfstartlink attr {/Border [0 0 0]} user {/Subtype /Link /A << /S /URI /URI (https://github.com/lhorse010/relverify) >>}\url{https://github.com/lhorse010/relverify}\pdfendlink}.

In summary, this paper makes the following contributions:

\begin{itemize}
    \item We formulate external failure detection for VLA policies as verifying task progress against the instruction, shifting the problem from predicting holistic failure verdicts to explicitly tracking task progress at the semantic level.

    \item We propose \textit{RelVerify}, an external monitor that uses an LLM to construct instruction-grounded task specifications and verifies observed object-relation changes against the expected task progression to detect semantic deviations during VLA execution.

    \item We evaluate \textit{RelVerify} on LIBERO-10 and real-robot manipulation tasks, demonstrating its effectiveness in failure detection and task-progress estimation across both simulated and physical environments.
\end{itemize}

\section{Related Work}
\label{sec:related-work}

\noindent\textbf{Robot failure detection.}
Existing failure detectors differ primarily in how they obtain task context. 
Methods operating on complete execution videos or policy-derived signals infer failures directly from observed behavior, producing failure scores, verdicts, or coarse-grained explanations~\cite{ye2025robofac,gu2026safe,agia2024unpacking,xu2025can}, without explicitly tracking which instruction-level task steps have been completed.
Step-aware verifiers assess intermediate execution states but often rely on externally provided subgoals, execution segments, or task boundaries~\cite{liu2023reflect,duan2024aha,pacaud2025guardian,zhou2025code}.
In contrast, our method derives the task specification from the instruction itself and tracks task progress from continuous execution observations without requiring externally provided task boundaries.

\noindent\textbf{Task structure for execution monitoring.}
Monitoring task progress requires knowledge of the expected execution structure. 
Existing approaches mainly obtain such structure from manually specified symbolic models or task-specific learning.
In classical plan-and-execute systems, the expected execution structure is encoded through symbolic action models~\cite{garrett2020pddlstream,garrett2021integrated}, temporal-logic specifications~\cite{wei2025hierarchical,10.1145/3510003.3510082}, or hierarchical task representations with explicit subtask dependencies~\cite{zhu2021hierarchical,motes2020multi}.
When such structure is not manually specified, prior work learns task steps, action preconditions and effects, or symbolic task decompositions from task-specific demonstrations and execution traces~\cite{diehl2021automated,sliwowski2024conditionnet,keller2025neuro}.
These lines of work motivate our structured representation of task progress. 
In line with recent efforts to apply LLMs to symbolic reasoning~\cite{10.1145/3832783.3834410}, \textit{RelVerify} leverages the commonsense knowledge of a pretrained LLM to infer the task specification from the language instruction and initial object relations.

\section{Method}
\label{sec:method}
\begin{figure*}[!htbp]
\centering
\includegraphics[width=0.85\textwidth]{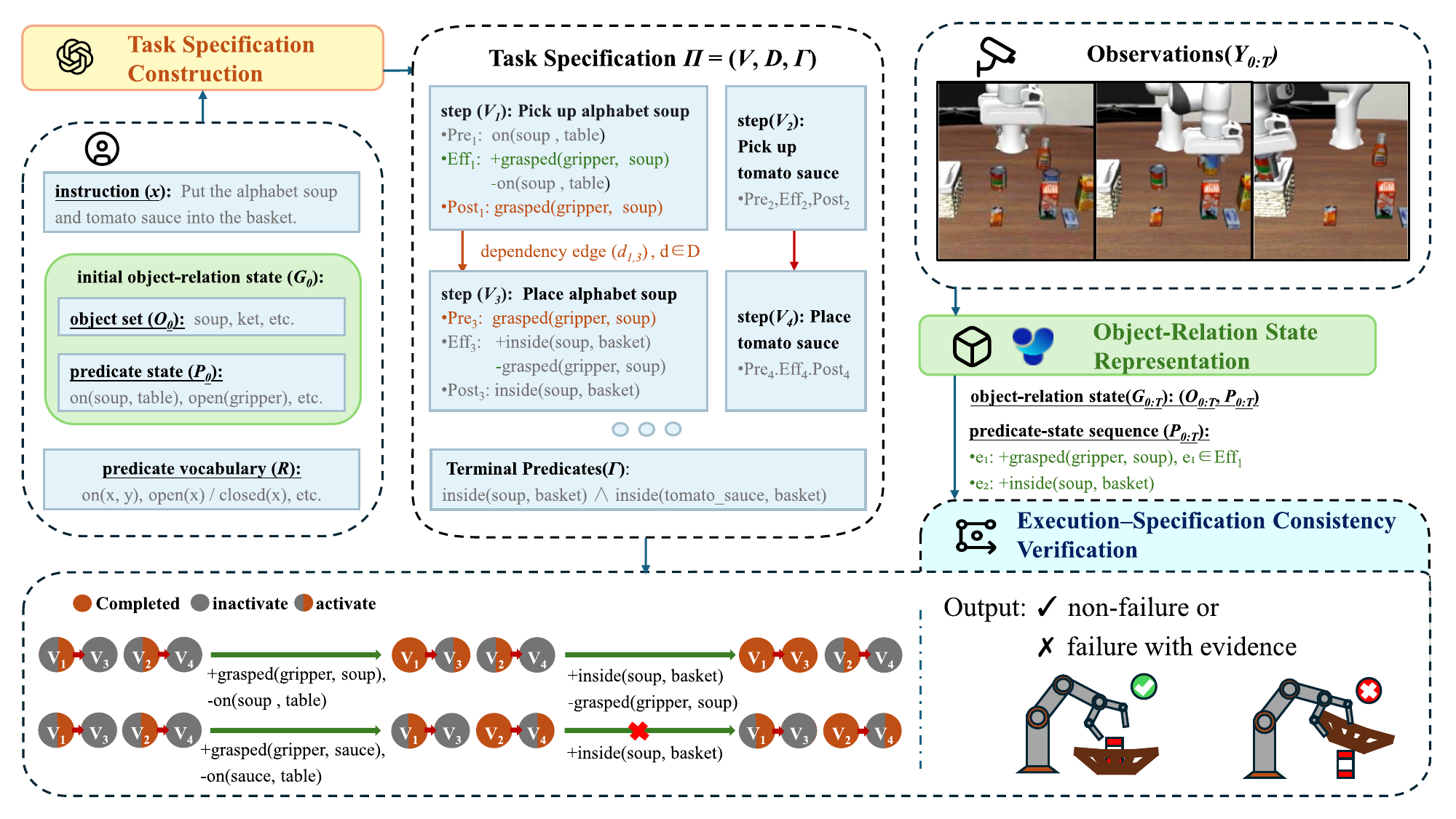}
\caption{
Overview of \textit{RelVerify}. Perceptual observations are abstracted into object-relation states using grounded predicates, while changes between consecutive states are encoded as signed predicate events. Using the instruction and the initial object-relation state, an LLM constructs a partially ordered task specification in the same predicate space. A deterministic task-progress monitor aligns observed predicate events with the specification and reports failures with predicate-level evidence.}
\label{fig:method-overview}
\end{figure*}

This section presents \textit{RelVerify}, an external task-progress monitor for detecting semantic deviations in VLA executions. We first describe how \textit{RelVerify} represents each state as a set of object relations and then formally define the task specification used by \textit{RelVerify}. We then describe how an LLM constructs a task specification from the instruction and the initial object-relation state. Finally, we present the verification procedure of the constructed specification, which checks observed relation changes against the constructed task specification to detect semantic deviations. Figure~\ref{fig:method-overview} illustrates the overall framework.

\subsection{Object-Relation State Representation and Task Specification Formalization}
\label{sec:method-definition}
This subsection introduces the object-relation state representation and the formal definition of task specification used by \textit{RelVerify}.

\noindent\textbf{Object-Relation state representation.} 
VLA executions are observed through perceptual inputs, typically visual observations, whereas \textit{RelVerify} monitors task progress in a structured object-relation space. 
To connect these two representations, \textit{RelVerify} assumes a predefined predicate vocabulary $\mathcal{R}$ that specifies the object relations available to the verifier.
Each predicate in $\mathcal{R}$ is associated with a rule for determining whether the corresponding relation holds over object instances in the scene.
For example, $\operatorname{inside}(o,c)$ holds when object $o$ satisfies the predefined containment rule with respect to container $c$.
A perception backend applies these rules to each observation and reports the grounded predicate atoms that currently hold. Formally, we denote this backend by $\phi_{\mathcal{R}}$, which maps an observation $Y_t$ to an object-relation state:
\[
G_t=\phi_{\mathcal{R}}(Y_t)=(O_t,P_t),
\]
where $O_t$ is the set of object instances reported by the perception backend and $P_t$ is the \emph{predicate state}, i.e., the set of grounded predicate atoms instantiated from $\mathcal{R}$ over objects in $O_t$ that hold at time $t$. 
\textit{RelVerify} does not assume a particular implementation of $\phi_{\mathcal{R}}$; it only requires a backend that provides the object instances and grounded predicate atoms used for verification.

\noindent\textbf{Task specification formalization.} A task specification $\Pi$ is expressed in the same predicate space as the observed object-relation states and is formally defined as:
\[
\Pi=(V,D,\Gamma),
\]
where $V$ is a set of high-level task steps, $D\subseteq V\times V$ is a set of dependency edges such that $(V,D)$ forms a directed acyclic graph (DAG), and $\Gamma$ is the set of terminal predicates encoding the completion requirements of the instruction.

Each step $v_i\in V$ represents a high-level unit of task progress:
\[
v_i=
(\mathrm{name}_i,
\mathrm{Pre}_i,
\mathrm{Eff}_i,
\mathrm{Post}_i).
\]
Here, $\mathrm{name}_i$ describes the semantic meaning of the step, $\mathrm{Pre}_i$ contains the grounded predicates required for the step to become active, $\mathrm{Eff}_i$ contains the signed predicate changes used to match the step with observed predicate events, and $\mathrm{Post}_i$ contains the grounded predicates required to mark the step as completed. 
$\mathrm{Pre}_i$, $\mathrm{Post}_i$, and $\Gamma$ contain positive grounded atoms, whereas $\mathrm{Eff}_i$ may contain both predicate additions and deletions.

Consequently, observed object-relation states, task-step conditions, expected relation changes, and instruction completion requirements are all defined within a shared predicate space.

\subsection{LLM-Based Task Specification Construction}
\label{sec:method-construction}

This subsection describes how \textit{RelVerify} constructs a task specification from the instruction and initial object-relation state through a two-stage LLM procedure.

The construction takes as input the instruction $x$, the initial object-relation state $G_0=(O_0, P_0)$, and the shared predicate vocabulary $\mathcal{R}$. 
Directly generating a specification from the complete initial state may expose the LLM to objects and relations irrelevant to the instruction, increasing grounding ambiguity and introducing unnecessary task steps. 
Accordingly, we first narrow the input context to the objects and relations most relevant to the instruction, and then construct the task specification from this focused context.

In the first stage, the LLM selects a set of task-relevant focus objects $O_0'\subseteq O_0$ based on $x$ and $G_0$, after which \textit{RelVerify} deterministically constructs the projected initial state $G_0'=(O_0', P_0')$ by retaining the selected objects and the predicates in $P_0$ whose arguments belong to $O_0'$.

In the second stage, the LLM receives $x$, the projected object-relation state $G_0'$, the predicate vocabulary $\mathcal{R}$, and a structured JSON schema.
It generates the task steps $V$, including their predicate-based preconditions, effects, and postconditions, together with the partial-order dependencies $D$. 
For a given task, a shared $G_0'$ allows the resulting specification to be reused across executions.
The terminal predicate set $\Gamma$ is then deterministically derived from non-transient postconditions that encode the completion requirements of the instruction.

A deterministic specification validator checks object and predicate references, step identifiers, signed effects, and the dependency DAG. 
If validation fails, the identified errors are returned to the LLM for regeneration. 
Specification construction uses no future observations or failure labels. 

\subsection{Execution–Specification Consistency Verification}
\label{sec:method-conformance}

This subsection presents the deterministic verifier that checks whether observed object-relation changes remain consistent with the task specification.
Given a task specification $\Pi=(V,D,\Gamma)$, a predicate-state sequence $P_{0:T}$, and an end-of-execution flag $b_{\mathrm{end}}$, it returns a failure/non-failure verdict and evidence for detected inconsistencies.
Algorithm~1 summarizes the procedure.

\begin{center}
\fbox{
\begin{minipage}{0.92\linewidth}
\scriptsize
\textbf{Algorithm 1: Execution--Specification Consistency Verification}\\
\textbf{Input:} task specification $\Pi=(V,D,\Gamma)$,
predicate-state sequence $P_{0:T}$,
end-of-execution flag $b_{\mathrm{end}}$\\
\textbf{Output:} verdict and evidence\\[2pt]
$\mathcal{E}_{\Pi}
\leftarrow
\displaystyle\bigcup_{v_i\in V}\mathrm{Eff}_i$
\alginlinecomment{Monitored effect events}
\\[2pt]
\algcommentline{Initialize task-progress interpretations from $P_0$ and $\Pi$}
$\mathcal{I}\leftarrow\mathrm{Initialize}(P_0,\Pi)$\\[2pt]
\textbf{for} $t=0,\ldots,T-1$ \textbf{do}\\[2pt]
\algcommentline[1em]{Update interpretations from observed events}
\hspace*{1em}$E_t^{\mathrm{relevant}}
\leftarrow
\Delta(P_t,P_{t+1})\cap\mathcal{E}_{\Pi}$\\[2pt]
\hspace*{1em}$\mathcal{I}
\leftarrow
\mathrm{Update}_{t\rightarrow t+1}
(\mathcal{I},E_t^{\mathrm{relevant}},P_{t+1},\Pi)$\\[2pt]
\hspace*{1em}\textbf{if} $\mathcal{I}=\emptyset$ \textbf{then}\alginlinecomment{No interpretation can accept the events}\\
\hspace*{2em}\textbf{return} failure with inconsistency evidence\\[2pt]
\textbf{if} $b_{\mathrm{end}}$ \textbf{then}\\[2pt]
\algcommentline[1em]{Check whether any interpretation represents task completion}
\hspace*{1em}\textbf{if not }
$\mathrm{HasTaskCompletion}(\mathcal{I},\Pi,P_T)$
\textbf{ then}\\[2pt]
\hspace*{2em}\textbf{return} failure with completion-failure evidence\\[2pt]
\textbf{return} non-failure
\end{minipage}
}
\end{center}

The verifier maintains a set $\mathcal{I}$ of feasible task-progress
interpretations.
Each interpretation summarizes one execution-consistent progress state, including the completed steps, the active steps---i.e., steps that are enabled but not yet completed---and the effect evidence accumulated for each active step. The initial interpretation set is constructed from $P_0$ and $\Pi$: initially, no step is completed, and steps whose dependencies and preconditions are satisfied become active.

The verifier monitors only the signed events specified by the step effects in the task specification, denoted by $\mathcal{E}_{\Pi}$.
For each transition from $  P_t  $ to $  P_{t+1}  $, the verifier constructs the relevant predicate event batch $  E_t^{\mathrm{relevant}}  $ by extracting the observed predicate changes and retaining those that belong to $  \mathcal{E}_{\Pi}  $.
Then the verifier uses $E_t^{\mathrm{relevant}}$ to update the task-progress interpretations $\mathcal{I}$.

Inspired by conformance checking in process mining~\cite{carmona2018conformance}, the update procedure of $\mathcal{I}$ is designed as aligning the relevant predicate event batch $E_t^{\mathrm{relevant}}$ with the legal task progress encoded by $\Pi$.
Because the object-relation abstraction may produce incomplete or unstable observations, the update procedure introduces two forms of observation tolerance mechanisms.
First, to account for missing predicate events, we do not require all effects of a step to be observed.
An active step $v_i$ is completed once at least one of its effects has been matched and all predicates in $\mathrm{Post}_i$ hold in $P_{t+1}$.
The matched effect provides evidence that the step has occurred, while the postconditions confirm that the expected semantic state has been reached.
Second, to account for repeated or delayed predicate events, the verifier permits an event to be ignored when it has already been matched by an active step or can be explained by a completed step.
Ignoring such an event leaves the current interpretation unchanged, preventing duplicated or delayed observations from eliminating an otherwise feasible interpretation.
This tolerance mechanism does not relax the task-order constraints: an event that can only be attributed to a step whose dependencies have not yet been satisfied still invalidates that interpretation.
Based on these criteria, the verifier uses $E_t^{\mathrm{relevant}}$ together with $P_{t+1}$ to update each interpretation: it marks active steps satisfying the completion criterion as completed and activates subsequent steps whose predecessor steps are completed and preconditions are satisfied.
Each feasible update produces a successor interpretation.
Events arising from the same state transition are considered jointly, so the update does not impose an arbitrary order within the event batch.

If no interpretation can accept an observed transition, $\mathcal{I}$
becomes empty.
The verifier then reports a failure because no task progress permitted by the specification remains consistent with the execution.

At execution end, the verifier accepts the execution if at least one
remaining interpretation has completed all task steps in $V$ and all
terminal predicates in $\Gamma$ hold in $P_T$; otherwise, it returns a
failure with completion-failure evidence.
For an unfinished execution prefix, non-failure only indicates that at
least one interpretation remains consistent with the observations so far.

\section{Experimental Setup}
\label{sec:experiments}

We evaluate \textit{RelVerify} across simulation and real-robot settings to examine its episode-level failure-detection effectiveness, the accuracy of its inferred task-progress states, its applicability with visually constructed object-relation abstractions, and its sensitivity to specification and monitor design.

\subsection{Simulation Evaluation Setup}
\label{sec:experiments-simulation}
We evaluate \textit{RelVerify} on 500 rollouts of the official $\pi_{0.5}$~\cite{intelligence2025pi_} checkpoint across LIBERO-10, including 10 unperturbed executions and 40 executions with perturbations enabled per task.
Following prior work~\cite{liu2023reflect,duan2024aha}, these 40 executions are equally divided among four perturbation types: premature gripper release, object displacement, end-effector translation, and end-effector rotation.
Perturbations are solely introduced to diversify execution outcomes; execution labels are assigned afterward using the LIBERO task-level success criterion, resulting in 262 successful and 238 failed executions. All methods are evaluated on the same executions, task instructions, and fixed episode-level labels.
For simulation experiments, object-relation states are computed from simulator-provided object poses using the predefined predicate-evaluation rules in $\mathcal{R}$ and provided as input to \textit{RelVerify}.

\subsection{Real-Robot Evaluation Setup}
\label{sec:experiments-real}
We evaluate \textit{RelVerify} on 100 teleoperated executions collected with a Stretch 3 robot across two manipulation tasks, which cover both sequential placement and spatial stacking, requiring ordering, grounding, and object-relation reasoning.
Each task includes 10 successful executions and 40 executions with intentionally induced semantic errors. 
The first requires placing a banana on a blue plate before placing an apple on the same plate; error cases include wrong-object grasp, incomplete banana placement, ordering violation, and incomplete apple placement. 
The second requires stacking a red block on a yellow block; error cases include wrong-object grasp, incomplete stacking, reversed stacking, and block drop. 
Teleoperation is used to reliably produce targeted execution outcomes, thereby isolating the evaluation of RelVerify from VLA policy performance while preserving real visual and physical interaction noise.
Video streams captured by the robot's head and wrist cameras are processed by YOLO-World~\cite{cheng2024yolo} to obtain object detections. 
The predefined predicate-evaluation rules associated with $\mathcal{R}$ are then applied to determine which grounded predicate atoms hold, yielding the object-relation states used by the monitor under the same abstraction as in simulation.

\subsection{Specification Generation Setup}
\label{sec:experiments-RelVerify-generation}
The task specifications used throughout the main evaluation are generated using GPT-5.5~\cite{openai2026gpt55}. 
One specification is generated per task and shared across all executions of that task, as their initial scenes have the same relevant object relations.

For the generator sensitivity analysis, we repeat the same procedure using two GPT-4.1 variants at different capability tiers GPT-4.1, GPT-4.1 Mini, as well as two models with distinct capability profiles, Claude Sonnet 4~\cite{anthropic2025claude4}, and Gemini 2.5 Pro~\cite{geminiteam2025gemini25}. For all models, we keep the task context, prompt, schema, and validation protocol fixed, and access them through the OpenRouter API using default decoding settings~\cite{openrouter2026parameters}.

\subsection{Step-Level Progress Annotation}
\label{sec:experiments-step-annotation}

To evaluate the correctness of \textit{RelVerify}'s step-level progress tracking, we manually annotate the completed steps for each execution according to a fixed protocol and use these annotations as the reference.
For execution $n$ and specification step $i$, let $\hat{y}_{n,i}=1$ indicate that step $i$ is completed in every task-progress interpretation retained by the monitor.
A human annotator reviews the corresponding execution video and assigns $z_{n,i}=1$ only if step $i$ is correctly completed in accordance with the task semantics, and $z_{n, i}=0$ otherwise.
The annotations are produced independently of \textit{RelVerify}'s predictions and are used only for evaluation.

\subsection{Episode-Level Failure-Detection Baselines}
\label{sec:experiments-baselines}

We compare \textit{RelVerify} with seven episode-level failure-detection methods. All methods are evaluated once on each trajectory in the fixed evaluation set under fixed inference settings, producing one binary verdict per execution.

\noindent\textbf{Video-based failure detectors.}
These methods make episode-level failure judgments directly from complete execution videos.
We adopt the open-source RoboFAC baseline, which takes the task instruction and the complete execution video as input and produces a binary failure judgment following its original full-video evaluation protocol.
Qwen3-VL uses the official Qwen3-VL-32B-Instruct-FP8 checkpoint~\cite{bai2025qwen3} under the same input and prediction setting, providing a general-purpose VLM baseline.

\noindent\textbf{Policy-signal-based failure detectors.}
These methods infer episode-level failures from policy-execution signals rather than explicit task semantics.
The SAFE baseline follows its original protocol, and is trained on an independently generated dataset under the same perturbation settings, with the training-set size set according to the configuration recommended by the original method.
The STAC baseline follows its original protocol and computes temporal action-consistency scores from standard inference outputs.

\noindent\textbf{Structured-input baseline.}
The Spec+Event-LLM baseline provides GPT-4.1 with the same structured inputs as \textit{RelVerify}---the instruction, initial object-relation state, generated specification, and signed event stream---but replaces deterministic verification with a direct episode-level judgment.

\noindent\textbf{Adapted subtask-verification baselines.}
These baselines adapt methods originally designed around explicit subtask descriptions or verification units to VLA executions without exposed subtask boundaries.
REFLECT-Adapted, based on \textsc{REFLECT}~\cite{liu2023reflect}, queries GPT-4.1 at each observed predicate event to determine whether the task is complete, remains feasible, or has entered an error state.
Guardian-Endpoint, adapted from Guardian~\cite{pacaud2025guardian}, treats the complete execution as a single verification unit, using the task instruction and the initial and final visual observations.
These variants evaluate the adapted protocols rather than the full native REFLECT and Guardian systems.

\subsection{Ablation Experiment Setup}
\label{sec:experiments-ablation-robustness}

We evaluate two variants to isolate the effects of specification structure and event alignment mechanism. 
The linear-specification variant preserves the task steps, predicates, and conditions of each task specification but imposes a total order over subgoals that are otherwise unordered. 
This isolates the contribution of partial-order specifications while keeping all predicates and task semantics unchanged.
The strict prefix-consistency variant requires each task-relevant predicate event to match the next step of a valid specification prefix and reports a violation when no such extension exists.
This comparison evaluates the benefit of the eventalignment mechanism used by the main monitor over strict event-by-event matching.

\subsection{Metrics}
\label{sec:experiments-metrics}

We evaluate \textit{RelVerify} at both the episode and step-progress levels.

\noindent\textbf{Episode-level failure detection.}
Treating failure as the positive class, let TP and FN denote detected and
missed failed executions, and let FP and TN denote successful executions
that are incorrectly flagged and correctly accepted, respectively.
We report failure recall and false-positive rate:
\[
\mathrm{Recall}
=
\tfrac{\mathrm{TP}}{\mathrm{TP}+\mathrm{FN}},
\qquad
\mathrm{FPR}
=
\tfrac{\mathrm{FP}}{\mathrm{FP}+\mathrm{TN}}.
\]

\noindent\textbf{Step-level progress tracking.}
For execution $n$, let
$C_n^\ast=\{i:z_{n,i}=1\}$ denote the human-annotated completed-step set
and $\hat{C}_n=\{i:\hat{y}_{n,i}=1\}$ denote the set reported by the monitor.
We report Progress-Set Exact Match (PSEM) and mean Progress-Set IoU (PSIoU):
\[
\mathrm{PSEM}=\tfrac{1}{N}\sum_{n=1}^{N}
\mathbb{I}[\hat{C}_n=C_n^\ast],\;
\mathrm{PSIoU}=\tfrac{1}{N}\sum_{n=1}^{N}
\tfrac{|\hat{C}_n\cap C_n^\ast|}{|\hat{C}_n\cup C_n^\ast|}.
\]
The IoU is defined as $1$ when both sets are empty.
PSEM measures the ability to exactly recover the complete progress state, whereas PSIoU assigns partial credit when only a subset of steps is mismatched.

\section{Results and Analysis}
\label{sec:results}

This section reports the main LIBERO-10 evaluation, real-robot validation, specification-generation sensitivity, and ablation results, 
with a focus on failure detection capability, step-level progress tracking performance and related evaluation metrics.

\subsection{Main Simulation Results}
\label{sec:results-main}

\begin{figure}[!ht]
    \centering
    \includegraphics[width=\columnwidth]{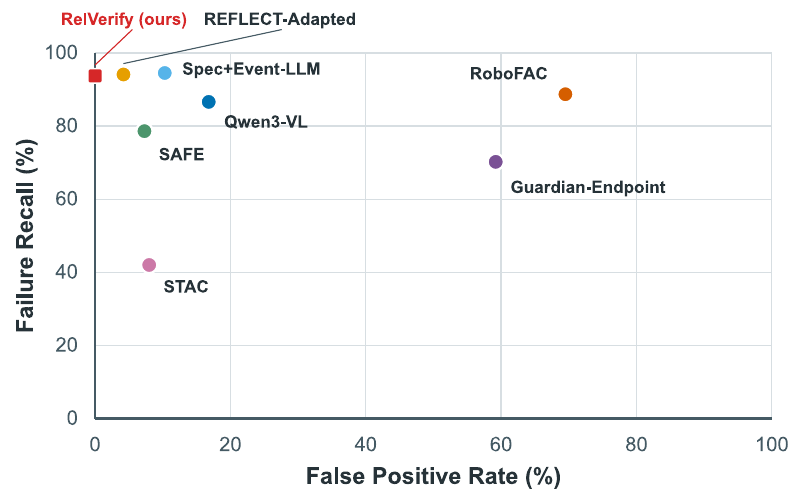}
    \caption{Comparison of our method and baselines for episode-level failure detection on LIBERO-10.}
    \label{fig:main-recall-fpr}
\end{figure}

\noindent\textbf{Episode-level Failure Detection Results} Figure~\ref{fig:main-recall-fpr} reports results on 500 $\pi_{0.5}$ executions.
\textit{RelVerify} detects 223 of 238 failed executions, achieving 93.7\% recall, while preserving all 262 successful executions, corresponding to an observed false-positive rate of 0.0\%.
Most missed failures arise from discrepancies between the simulator's success criteria and the object-relation rules; for example, a slightly misplaced object may satisfy the inferred spatial relation but fail the simulator's placement criterion.

The video-based baselines perform less favorably despite access to complete execution videos.
Qwen3-VL achieves 86.6\% recall with a 16.8\% false-positive rate, while RoboFAC reaches 88.7\% recall but incorrectly flags 69.5\% of successful executions.
RoboFAC's high false-positive rate may partly reflect distribution shifts in robots, environments, and execution patterns between its original setting and LIBERO/$\pi_{0.5}$.
Policy-feature baselines yield lower false-positive rates than video-based methods but miss more failures.
SAFE offers the better tradeoff within this group, with 78.6\% recall and a 7.3\% false-positive rate, whereas STAC achieves only 42.0\% recall at a comparable false-positive rate of 8.0\%.
Given the same structured inputs as \textit{RelVerify}, Spec+Event-LLM improves recall only marginally, from 93.7\% to 94.5\%, while increasing the false-positive rate from 0.0\% to 10.3\%. This matched-input comparison favors the deterministic verifier over direct episode-level LLM judgment.
Among the adapted subtask-verification baselines, REFLECT-Adapted achieves comparable recall (94.1\%) but incurs a 4.2\% false-positive rate and requires one LLM query every 17.3 control steps on average. 
In contrast, \textit{RelVerify} requires no additional LLM calls after specification generation.
Guardian-Endpoint achieves 70.2\% recall with a 59.2\% false-positive rate, indicating that the endpoint-only adaptation is less effective in this setting.

Overall, \textit{RelVerify} achieves the best balance of high recall, zero observed false positives, and inference efficiency among the evaluated methods.

\begin{figure}[!ht]
    \centering
    \includegraphics[width=\columnwidth]{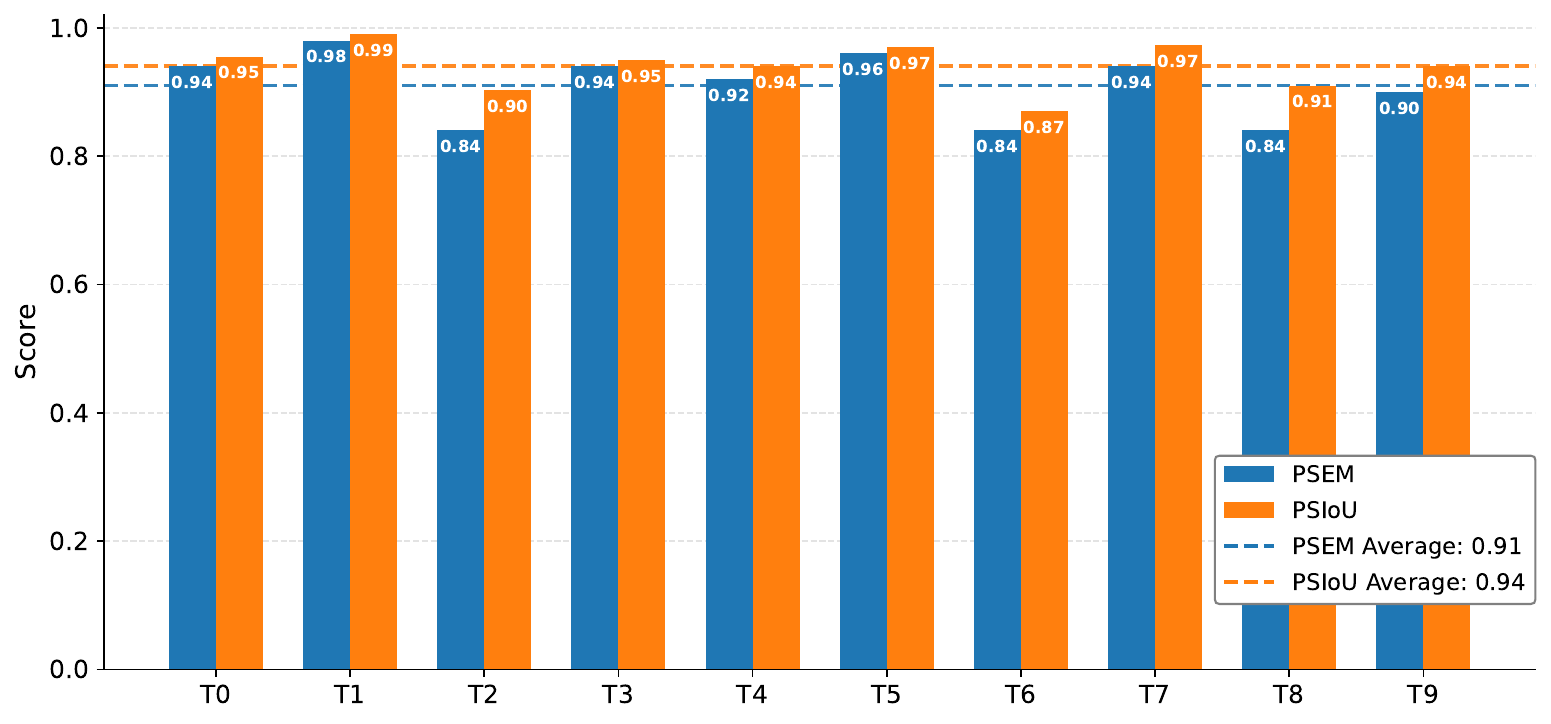}
    \caption{Step-level progress tracking performance of RelVerify across tasks on LIBERO-10.}
    \label{fig:psem_and_psIoU}
\end{figure}

\noindent\textbf{Step-level Progress Tracking Results}
Across 500 executions (50 per task), \textit{RelVerify} achieves a PSEM of 91.0\% and a mean PSIoU of 94.0\%, indicating that the recovered progress states closely match the ground-truth annotations. 

Figure~\ref{fig:psem_and_psIoU} shows consistently strong performance across diverse task structures, suggesting that the proposed predicate-based monitoring generalizes well to different long-horizon manipulation sequences. The consistently higher PSIoU than PSEM suggests that most discrepancies are confined to local ambiguities around step-transition boundaries rather than failures to recover the overall execution progress.

Overall, these results demonstrate that \textit{RelVerify} can reliably recover semantic task progress throughout long-horizon execution, enabling fine-grained execution monitoring beyond conventional episode-level success evaluation.

\noindent\textbf{Qualitative Analysis of Progress-State Disagreements}

\begin{figure}[!htbp]
    \centering

    \begin{subfigure}[t]{0.48\linewidth}
        \centering
        \includegraphics[width=\linewidth]{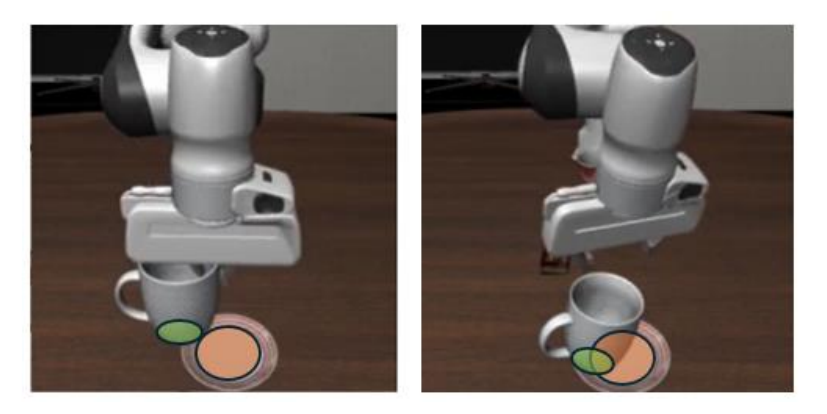}
        \caption{Spatial tolerance mismatch.}
        \label{fig:case1}
    \end{subfigure}
    \hfill
    \begin{subfigure}[t]{0.48\linewidth}
        \centering
        \includegraphics[width=\linewidth]{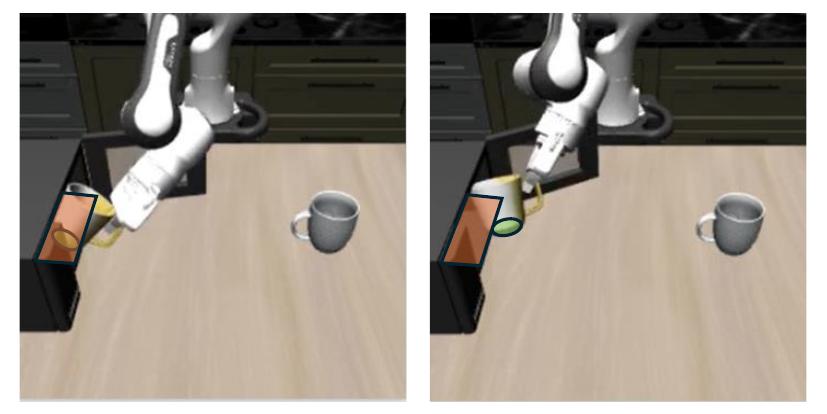}
        \caption{Temporal stability mismatch.}
        \label{fig:case2}
    \end{subfigure}

    \caption{
    Two categories of progress-state disagreements between the monitor and human annotations.
    }
    \label{fig:qualitative}
\end{figure}

 We manually analyze cases where the monitor's progress state disagrees with human annotations, find that the observed disagreements can be broadly categorized into two representative patterns, illustrated in Figure~\ref{fig:qualitative}.

Figure~\ref{fig:case1} illustrates that although human annotators consider the mug successfully placed on the plate, an acceptable spatial offset prevents the perception backend from establishing the corresponding relation.

Figure~\ref{fig:case2} shows that the perception backend may detect containment before placement is stable, causing a premature predicate update relative to human annotation.

These observations suggest that inaccuracies in the underlying perception backend may affect the performance of \textit{RelVerify}.

\subsection{Real-Robot Results}
\label{sec:results-real}

\begin{table}[!htbp]
\centering
\scriptsize
\resizebox{\linewidth}{!}{%
\begin{tabular}{lrrrrrr}
\hline
Real-robot task & Recall & FPR & PSEM & PSIoU \\
\hline
Banana then apple on blue plate
    & 100.0 & 0.0 & 92.0 & 92.0 \\
Red block on yellow block
    & 100.0 & 0.0 & 100.0 & 100.0 \\
Overall
    & 100.0 & 0.0 & 96.0 & 96.0 \\
\hline
\end{tabular}
}
\caption{Real-robot performance on task-level failure detection and completed-step tracking. All values are percentages.}
\label{tab:real-results}
\end{table}

Table~\ref{tab:real-results} summarizes the real-robot experiment results. 
Taken together, \textit{RelVerify} performs reliably on the evaluated real-robot manipulation tasks at both the task and step levels.
It correctly retains all 20 successful executions and detects all 80 evaluated error executions, achieving 100.0\% recall with a 0.0\% false-positive rate.
At the step level, the complete predicted progress set matches the manual annotation for 46 of 50 executions in the first task, yielding 92.0\% PSEM and 92.0\% PSIoU. 
All 50 executions match in the second task, yielding 100.0\% for both metrics. 
Consistent with the simulation results, manual inspection reveals that the four mismatches in the first task stem from errors in visual object identification and grasp-relation association.
These results provide further support for the applicability of \textit{RelVerify} to physical manipulation tasks.

\subsection{Specification-Generator Sensitivity}
\label{sec:results-RelVerify-generation}
\begin{table}[!htbp]
\centering
\scriptsize
\begin{tabular}{@{}lccc@{}}
\hline
Model & Valid & Recall & FPR \\
\hline
GPT-5.5, Claude Sonnet 4, Gemini 2.5 Pro, GPT-4.1
    & 10/10 & 93.7 & 0.0 \\
GPT-4.1 Mini
    & 9/10 & 94.5 & 9.9 \\
\hline
\end{tabular}
\caption{Specification generation results across models.}
\label{tab:RelVerify-generation-results}
\end{table}
Table~\ref{tab:RelVerify-generation-results} reports the specification-generation results obtained using different LLMs.
GPT-5.5, Claude Sonnet 4, Gemini 2.5 Pro, and GPT-4.1 each produce 10/10 correct specifications and yield identical failure-detection performance.
GPT-4.1 Mini produces 9/10 correct specifications and is the only one that changes the final detection results.

The GPT-4.1 Mini mismatch occurs on one task, where ``in the basket'' is mapped to \texttt{on(obj, basket)} rather than \texttt{inside(obj, basket)}.
This changes the monitored task semantics and increases the false-positive rate to 9.9\%.
Overall, specifications generated by most LLMs yield identical downstream detection performance, suggesting that the method is generally robust to the choice of LLM used for specification generation.

\subsection{Ablation Experiment Results}
\label{sec:results-ablation-robustness}
\begin{figure}[!htbp]
    \centering
    \includegraphics[width=0.8\linewidth]{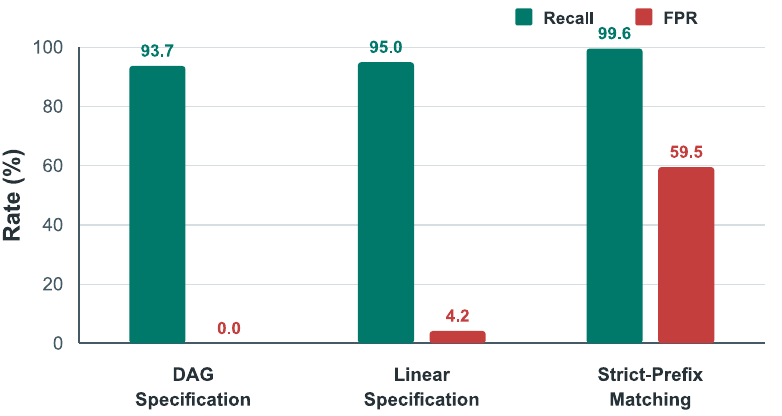}
    \caption{Ablation Experiment Results on LIBERO-10. }
    \label{fig:ablation-recall-fpr}
\end{figure}

Figure~\ref{fig:ablation-recall-fpr} compares the impacts of specification structure and event-alignment semantics. 
The default partial-order specification detects 223 failed executions without false positives. 
The total-order specification introduces a 4.2\% false-positive rate by incorrectly rejecting acceptable variations in step order.
The strict prefix-consistency variant achieves 99.6\% recall at the cost of a substantially higher false-positive rate (59.5\%).
Requiring every task-relevant event to be consistent with a single specification prefix is overly sensitive to benign execution variations and transient predicate mismatches.
Together, these results support the use of partial-order steps to preserve execution flexibility and event alignment for task progress interpretation.

\section{Conclusion}
\label{sec:conclusion}

This paper presents \textit{RelVerify}, an external task-progress monitor for detecting semantic deviations in VLA executions.
\textit{RelVerify} constructs an instruction-grounded task specification from the initial object-relation state and uses a deterministic
verifier to determine whether observed object-relation changes remain consistent with feasible task-progress interpretations.
This formulation enables explicit progress tracking and interpretable failure evidence without requiring access to policy internals or externally provided task-step boundaries.
On LIBERO-10, \textit{RelVerify} achieves 93.7\% episode-level failure recall with no observed false positives and a 91.0\% exact-match rate for completed-step-set tracking.
Real-robot experiments further support its applicability to physical manipulation tasks.

\noindent\textbf{Limitations and Future Work.}
\textit{RelVerify} currently relies on a predefined predicate vocabulary, which may limit its applicability when task-relevant relations are not covered by the available predicate space.
Future work may explore using foundation models to dynamically define new predicates together with the tool compositions and evaluation rules needed to determine them.
Task-specification quality may also degrade when using less capable language models.
Further work could reduce this dependence through stronger specification constraints, automated refinement, and additional contextual support for specification construction.

\section*{Acknowledgments}
We thank the anonymous reviewers for their insightful comments and suggestions. This work was supported by the National Natural Science Foundation of China (Grant No.~62472100).

\bibliography{references}

\end{document}